\documentclass[preprint,12pt]{elsarticle}

\usepackage{graphicx}
\usepackage{amsmath}
\usepackage{amssymb}
\usepackage{booktabs}
\usepackage{hyperref}
\usepackage{url}

\journal{}

\begin{document}

\begin{frontmatter}

\title{Towards Accessible Embodied Presence: A Fog Computing Pipeline for Full Body Avatar Tracking in Virtual Reality}

\author[nus]{Adrian Xuan Wei Lim}
\ead{adrian.lim@u.nus.edu}

\author[cmu]{Lynnette Hui Xian Ng\corref{cor1}}
\ead{lynnetteng@cmu.edu}

\cortext[cor1]{Corresponding author}

\address[nus]{National University of Singapore}
\address[cmu]{Carnegie Mellon University}

\begin{abstract}
Full body avatar tracking in virtual reality (VR) enables users to see and control a virtual representation of their body in real time, a capability central to embodied presence. Despite its significance, full body tracking remains inaccessible to most consumer VR users, who are limited to head and hand tracking devices like the Oculus Quest, and existing solution of full-body tracking requires specialized hardware like sensor arrays that are expensive and difficult to set up.
We present a fog computing pipeline that achieves full body tracking and VR projection using only a consumer smartphone and VR headset. An iPhone captures body joints via ARKit and broadcasts them over LAN to an Oculus Quest which receives, transforms and renders the joint data as a first person avatar at 90FPS. A velocity-based extrapolation algorithm handles frame-rate mismatch between the iPhone and the VR headset and packet losses, reducing error by eight times. A pilot study of fiteen participants achieves a mean system latency of $13.12ms$, below the 20ms VR threshold with no repoted dizziness. Qualitative participant feedback indicate experiencing embodiment through temporal synchrony with the avtar and body ownership of seeing the full body in VR.
\end{abstract}


\end{frontmatter}

\section{Introduction}
Full body avatar tracking in Virtual Reality (VR) creates a sense of embodied presence when users see a virtual body that mirrors their movements from head to toe in real time. Such an embodied experience of watching one's arms move in a shared virtual space has been shown to strengthen body ownership, virtual presence and self-identification with one's avatar \cite{gonccalves2022evaluation,kilteni2012sense}. VR embodiment has also been shown to provide language, cognition, therapeutic and educational benefits, with a wide variety of applications being developed in these areas for the benefit of society \cite{antle2009body,gomes2021dance}. However, despite its significance, full body tracking remains largely inaccessible to consumer VR users. The Oculus Quest is one of the most widely adopted consumer VR platforms, but provides only head and hands tracking, leaving the rest of the body absent from the virtual environment \cite{kelly2022distance}. Existing solutions require hardware like specialized computers to run the algorithm, wearable sensors (i.e. Xsens IMU suits), sensor arrays (i.e. Microsoft Kinect, array of webcameras), which are expensive and difficult to set up, placing full body VR out of reach for most users \cite{yang2022hybridtrak}.

We address this with a fog computing pipeline that uses a smartphone as a body-tracking device. Modern iPhones, equipped with Apple's ARKit framework can detect body joints in 3D space without external sensors. We then compress and broadcast the data over a Local Area Network (LAN) to a VR headset, where it is fused with native head and hand tracking to produce a complete, first-person full body avatar.
We also performed a pilot user study with fifteen participants, which revealed that the system achieves a latency of $<20$ms, produces no dizziness and elicits genuine body ownership responses. In this paper, we make the following contributions: (1) We developed a fog compute pipeline for real-time full body tracking and VR avatar projection using only an iPhone and a VR headset. This pipeline showcases the possibility of using consumer devices to perform full body tracking. (2) A coordinate transformation and velocity extrapolation algorithm for robust body reconstruction real network conditions. This algorithm allows the system to reduce latency between the VR portrayal and the user's movements, making the visual smoother. (3) A pilot user study demonstrating embodied presence with qualitative analysis, and an analysis of design implications for social VR gaming. For knowledge sharing, we provide the code to the system and the anonymized results of our user study in \url{https://bit.ly/4wBNJFr}.

\section{Related Work}
The sense of embodiment comprises of three components: self-location, agency, and body ownership \cite{kilteni2012sense}. Full-body visibility addresses all three by providing congruent visual and proprioceptive feedback. A synchronously moving virtual body has is central to place illusion and plausibility in VR, which are two core mechanisms underpinning the sense of body presence \cite{slater2022separate}.
Non-verbal communication like posture, gait and gesture is central to social connection, and even so in VR. How users present and perceive their bodies in social VR is a primary mechanism through which identity and social connections are negotiated \cite{freeman2021body}, and that everyday collaborative activities in social VR depend on embodied coordination \cite{freeman2022working}, including whole-body movement that upper-body-only tracking cannot support.
The Proteus Effect further emphasizes the importance of full body avatar fidelity, stating that the avatar appearance shapes the user's self-concept and in-world behavior \cite{yee2007proteus}. The visual immersion effect, the communication benefits and the psychological behavior effect motivate our design goal to make embodied full body presence accessible on consumer hardware.

Full-body tracking from visual input typically uses RGB or RGBD cameras with convolutional or recurrent neural networks to estimate articulated 3D skeletons \cite{bogo2016keep,freeman2022working}. In the VR realm, most systems rely on static depth sensors \cite{caserman2019survey}, multi-camera arrays \cite{baak2011data} or wearable IMUs \cite{moniruzzaman2023wearable}, each incurring cost and setup complexity.
Recent work has proposed non-intrusive full body tracking using human pose estimation \cite{mayer2025no} and webcam-based approaches \cite{yang2022hybridtrak} to reduce the hardware requirements, but both remain tethered to a fixed computer. In the direction of making embodied presence accessible, we reduce the form factor further to a handheld mobile phone, which also removes the stationary constraint.

In using a mobile phone we make use of fog computing principles, which is the performance of computation at the network edge so to reduce the latency and bandwidth of the demands of centralized cloud processing \cite{mayer2025no}. For VR, any latency above 20 ms can cause perceptible discomfort \cite{raaen2015measuring}, therefore edge processing provides hope to reduce latency. Our work builds on past work in fog computing to use edge devices like mobile phones to reduce the latency between the user's movement and visual \cite{shi2019mobile,dastjerdi2016fog}, providing a more seamless VR experience.

\section{Methodology}
\begin{figure*}[htbp]
\centering
\includegraphics[width=0.8\textwidth]{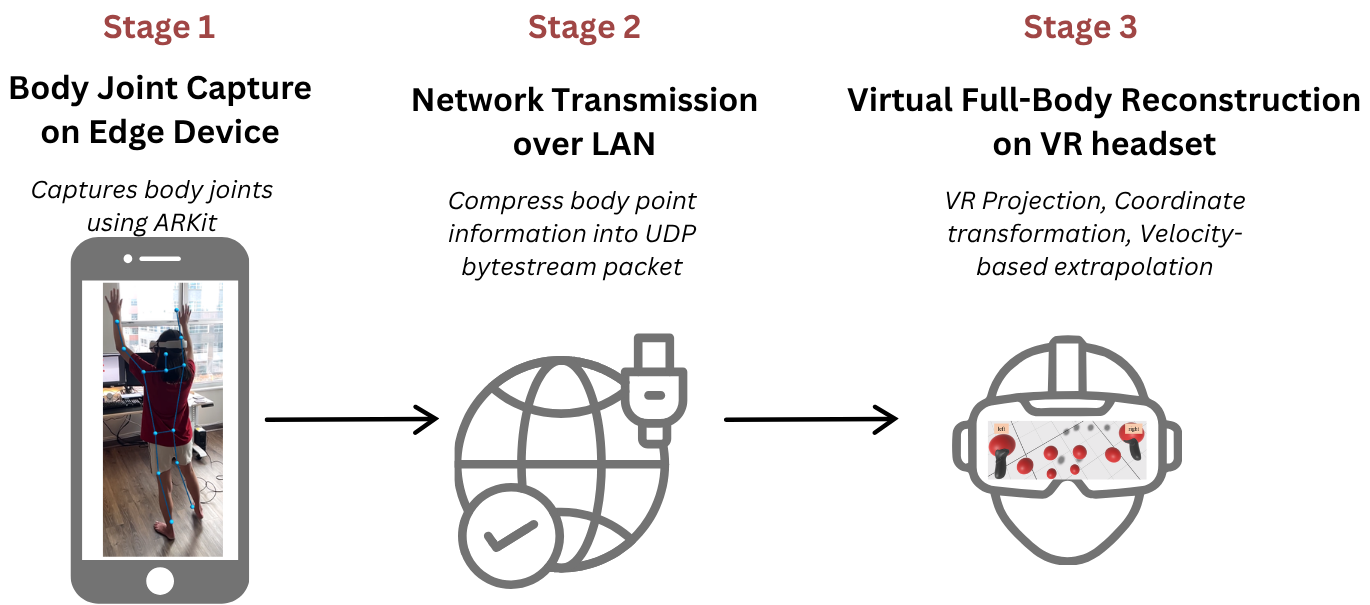}
\caption{Overview of Pipeline of Full Body Tracking}
\label{fig:overview}
\end{figure*}

\subsection{System Design}
\autoref{fig:overview} shows our three-stage pipeline. Stage 1: Body Joint Capture lives on the iPhone which detects body joints and encodes them as a bytestring. Stage 2: Network Transmission broadcasts the the body joint information over LAN using User Datagram Protocol (UDP). Finally, in Stage 3: Virtual Full-Body Reconstruction, the system on the Oculus Quest receives, transforms and renders the joint data as a first-person avatar at 90 FPS. This system requires no internet connection, no calibration hardware and no additional devices beyond an iPhone and a VR headset.

\subsubsection{Stage 1: Body Joint Capture} 
\begin{figure*}[htbp]
\centering
\includegraphics[width=\textwidth]{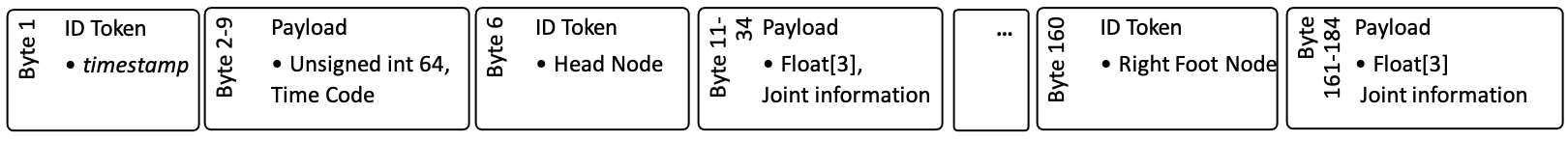}
\caption{Structure of the UDP bytestream packet. Each packet contains a timestamp, the joint index and the $(x,y,z)$ position tuples for the 33 body joints.}
\label{fig:bytestream}
\end{figure*}

We use an iPhone with Apple's ARKit framework to capture 33 body joint positions as 60 FPS (Frames Per Second). We tested iPhone models from 13 to 17, and all were able to implement our current design. ARKit returns each joint as an $(x,y,z)$ coordinate in the phone's local coordinate space. We assemble these into a bytestream: a \texttt{uint64} timestamp, followed by a joint index token and \texttt{float3} tuple for each joint. The schematic of this bytestream is presented in \autoref{fig:bytestream}.

\subsubsection{Stage 2: Network Transmission} Bytestreams that represent the body joints are transmitted as UDP broadcast packets over LAN. We use UDP rather than TCP because the UDP protocol prioritizes speed over error checking and handshaking, and in our context, stale body frame data is preferable to delayed guaranteed delivery. The phone broadcasts each frame once, then all headsets on the same network receive the broadcast packet simultaneously. This mechanism enables future multi-viewer scenarios without additional infrastructure.

Under our experimental LAN conditions, the base network latency between the phone and the VR headset was $1.90\pm2.43ms$, and the packet drop rate was below 1\%. These values represents the latency and packet drop rate where no bytestream packets are sent. The dominant source of the effective latency is the 60/90 FPS mismatch between the phone and the headset, which we address in the section of Stage 3 / Extrapolation.

\subsubsection{Stage 3: Virtual Full-Body Reconstruction}
For the VR projection, we divide the body joints into two types and treat them separately. The first group are the anchor points, which are directly provided by the VR headset. These are the head and hand joints. We use these positions as-is, because they are more accurate as native outputs of the head-mounted VR display. The second group are non-anchor points like the torso, legs and feet, which are derived from translating the phone camera coordinates into the VR headset space.

To transform the coordinates of non-anchor point, we extend prior work that uses only the head as a pivot to incorporate both head and hand anchor points \cite{borland2013integrating}, improving the accuracy of the full-body reconstruction. Each edge device (the phone and VR headset) provides the position of a \texttt{Head} and \texttt{Root} joint, which anchors the body in its own local coordinate space. Using these positions, we construct the \texttt{Look, Up} and \texttt{Right} unit vectors for each device using \autoref{eq:transformpoints}.

\begin{equation}
\begin{aligned}
P_{\text{headset coordinate}} = [H][P]^{-1}P_{\text{phone coordinate}}
\end{aligned}
\label{eq:transformpoints}
\end{equation}

The \texttt{Look, Up} and \texttt{Right} unit vectors are then assembled in a 4x4 transformation matrix for the VR headset (\autoref{eq:transformmatrix}), representing the headset's head pose in terms of the unit vectors. The transform matrix for coordinates of a phone is constructed analogously using the Phone's \texttt{Head} and \texttt{Root} coordinates (\autoref{eq:phonetransformmatrix}). Finally, given both transform matrices, for every non-anchor joint position received from the phone, we map it to the VR headset's coordinate space using \autoref{eq:transformpoints}.

\begin{equation}
\begin{aligned}
[H] = [&\text{Look}_{\text{Headset.Head}},
\text{Right}_{\text{Headset.Head}}, \\
&\text{Up}_{\text{Headset.Head}},
\text{Position}_{\text{Headset.Head}}]
\end{aligned}
\label{eq:transformmatrix}
\end{equation}

\begin{equation}
\begin{aligned}
[P] = [&\text{Look}_{\text{Phone.Head}},
\text{Right}_{\text{Phone.Head}}, \\
&\text{Up}_{\text{Phone.Head}},
\text{Position}_{\text{Phone}}]
\end{aligned}
\label{eq:phonetransformmatrix}
\end{equation}

This coordinate transformation process anchors all the phone-space coordinates to the headset's native head pose. With the non-anchor points transformed and the headset's native head and hand points, we have now a full set of body joint positions. We render these positions as a series of spheres in the VR environment for visual impact. This blends the headset-native tracking of anchor points with phone-derived tracking of non-anchor points, providing a first-person view of the user's complete body.

One challenge arising from this pipeline is positional error, which is especially relevant when data is compressed and transmitted over a network where packet dropping can occur. Here, the phone capture of 60 FPS is lower than the VR 90 FPS render rate, which means there is a gap in movement. For a smooth avatar motion, we perform an extrapolation process which provides the illusion that the VR projection is in sync with the user's actual motion. This technique has been used in prior work where data received by the VR headset is sparse and requires inference of joint orientations to produce realistic walking poses \cite{freeman2021body}. We extend the technique to perform extrapolation across a LAN, projecting realistic continuous movement.
At each frame $f$, we compute joint velocity from successive positions using \autoref{eq:extrapolation_vel}, then project the predicted position at the current render time with \autoref{eq:extrapolation_pos}. When the render frame is not refreshed with new phone data, the system fills the gap through an extrapolated frame to project on the VR headset.

\begin{equation}
\begin{aligned}
\overrightarrow{\text{Velocity}}_f = \frac{(\overrightarrow{\text{Position}_f} - \overrightarrow{\text{Position}_{f-1}})}{(\text{time}_f - \text{time}_{f-1})}
\end{aligned}
\label{eq:extrapolation_vel}
\end{equation}

\begin{equation}
\begin{aligned}
\overrightarrow{\text{Position}_{f\_{predicted}}} = \overrightarrow{\text{Position}_f} + \\
(\text{time}_{\text{current}} - \text{time}_f)(\overrightarrow{\text{Position}_{\text{velocity}}})
\end{aligned}
\label{eq:extrapolation_pos}
\end{equation}

\subsection{Evaluation}
We conducted a pilot study with fifteen participants ages 25 to 40. None of the participants actively play VR games, providing a VR-naive sample. Each participant interacted with the system for ten minutes, dancing freely to a music track selected to elicit full body movement across a variety of postures and tempos.

For quantitative evaluation, we measured the positional drift as the average Euclidean distance between the reconstructed 3D joint positions and the ground truth positions. The native headset tracking provides the ground truth for the anchor points (i.e., the head and hands). We define positional drift as the vector difference between ground truth and predicted positions across anchor points. For each body frame, we average the drift across the anchor points to obtain a single per-frame value. The calculation of positional drift is calculated in \autoref{eq:positiondrift}. For non-anchor points, the error incurred consists of both drift and extrapolation. The extrapolation error isolates the additional error introduced by the extrapolation algorithm. For each body frame, we average $\text{Position}_{extrapolation}$ across non-anchor points to obtain a per-frame extrapolation error value over the $\text{Position}_{drift}$ error, as in \autoref{eq:nonanchorpoints}.

\begin{equation}
\begin{aligned}
\overrightarrow{\text{Position}_{drift}} = \overrightarrow{\text{Position}_{truth}} - \overrightarrow{\text{Position}_{prediction}}
\end{aligned}
\label{eq:positiondrift}
\end{equation}

\begin{equation}
\begin{aligned}
\overrightarrow{\text{Position}_{\text{extrapolation}}} = \overrightarrow{\text{Position}_{drift}} + \\\overrightarrow{\text{Position}_{prediction}} - \overrightarrow{\text{Position}_{truth}}
\end{aligned}
\label{eq:nonanchorpoints}
\end{equation}

Latency is measured as the difference between the packet timestamp ad the headset and the body joint reading timestamp embedded in the packet at the phone. This represents the end-to-end time from when the body frame is encoded on the iPhone to when it is received by the Oculus Quest.

\begin{figure}[htbp]
\centering
\includegraphics[width=0.5\textwidth]{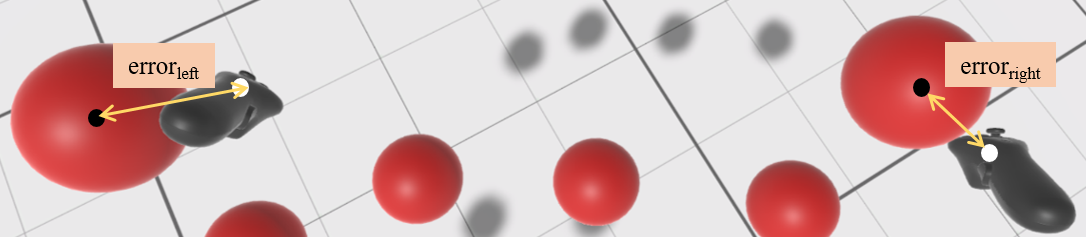}
\caption{Illustration of positional drift calculation of anchor nodes. For a single frame, the drift is calculated as the average Euclidean distance between the anchor points (represented with the controller) and the reconstructed point (represented with the red sphere). This figure shows two of the points used: the left and right hand points.}
\label{fig:error}
\end{figure}

\begin{figure}[htbp]
\centering
\includegraphics[width=0.7\textwidth]{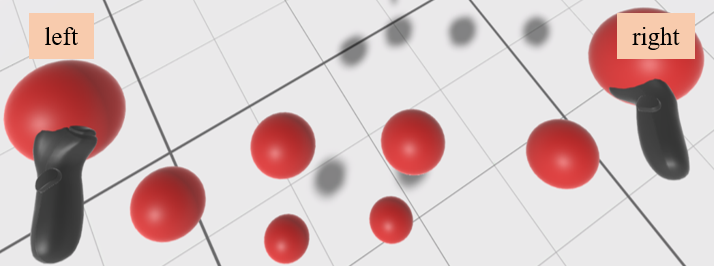}
\caption{Illustration of projected VR image where positional drift is accounted for. The projected hand points (red spheres) match up with the ground truth (controllers), giving the image of the controller being within the spheres.}
\label{fig:noerror}
\end{figure}

For qualitative evaluation, participants were asked two semi-structured questions after their sessions:

\textit{(1) Avatar Fidelity: How did the system feel to use? How well did the avatar reflect your movements?}

\textit{(2) System Potential: In what situations or applications would you use this kind of full body tracking?}

The responses obtained were independently coded by two researchers using thematic analysis, and the disagreements were resolved by discussion. We present the themes in the feedback received in \autoref{sec:qual_results}.

\section{Results}
\begin{figure*}[htbp]
\centering
\includegraphics[height=0.3\textheight]{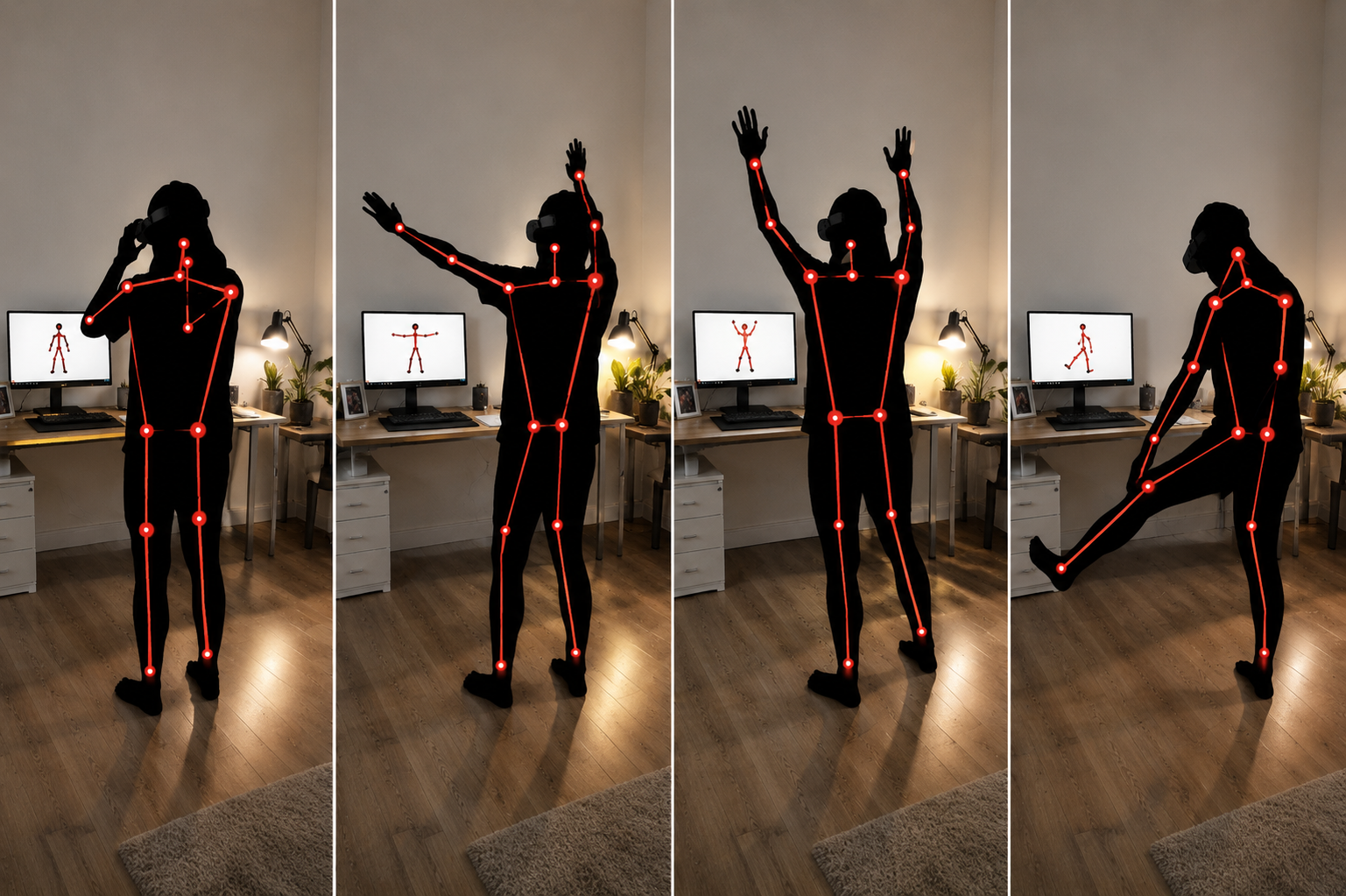}
\caption{Screenshots of the system from the iPhone. Blue overlay on the iPhone shows the extracted body joints. Red spheres on the VR display show the projected avatar from the user's first person perspective.}
\label{fig:results}
\end{figure*}

\autoref{fig:results} shows four frames of the system from the iPhone point of view. The iPhone is capturing body joints of dancing user, and the computer screen showcases how the user sees the main skeleton. Blue overlay on the iPhone shows the extracted body joints. Red spheres on the VR display show the projected avatar from the user's first person perspective.

\subsection{Quantitative Results}
\autoref{tab:system_results} summarizes the quantitative results collected across all participants. The positional drift error (4.28cm) is higher than the extrapolation error (1.37cm) because the drift measures the absolute positional displacement, which grows with how much users move, while extrapolation error measures only the velocity prediction residual. When we removed the extrapolation module from the system, the error of the non-anchor points increases from 1.37cm to 10.91cm, an 8x increase, which confirms the algorithm's contribution.

The system latency of 13.12ms falls below the 20ms VR comfort threshold \cite{raaen2015measuring}. The dominant contributor of this latency is the 60/90 phone/VR headset mismatch. The phone produces a new frame every 16.7ms, while the headset renders every 11.1ms, so the body joint data on the VR is on average 1-2 render frames old. Since the base network latency at 1.90ms is low, and the packet drop under LAN was below 1\%, the extrapolation step that is needed to smooth the avatar representations was primarily due to the frame rate mismatch rather than network loss.

\begin{table}[htbp]
\centering
\small
\begin{tabular}{@{}lc@{}}
\toprule
\textbf{Metric} & \textbf{Value} \\
\midrule
Positional drift (anchor points) & $4.28 \pm 10.41$ cm \\
Extrapolation error (non-anchor points) & $1.37 \pm 4.41$ cm \\
Positional error Without extrapolation (non-anchor points) & $10.91 \pm 9.41$ cm \\
System latency & $13.12 \pm 11.12$ ms \\
Base network latency & $1.90 \pm 2.43$ ms \\
Packet drop rate & $<1\%$ \\
\bottomrule
\end{tabular}
\caption{Quantitative Results (mean $\pm$ std. dev.)}
\label{tab:system_results}
\end{table}

\subsection{Qualitative Results}
\label{sec:qual_results}
In response to the question on Avatar Fidelity, the most consistent theme was first-person body visibility. Participants spontaneous reacted on seeing lower-body joints, reacting, ``Oh, I can see my feet as well", and ``I can see myself doing jumping jacks". Such reactions indicated that the system produced a sense of proprioception. In general, reactions suggested that the system tracks low-frequency movements (whole-body translation), and mid-frequency movements (limb gestures) fairly accurate. High-frequency and fine-grained movements like fingertip motion exceed the system's resolution, which is consistent with the limits of single-camera body tracking approaches \cite{amprimo2024hand}.

Another theme that surfaced within the post-session comments was synchronization. Some participants noted close temporal alignment between their movements and the avatar (``the VR matches my hands sufficiently", ``spheres moved very fast, quite in sync with my movements"), while others noted the occasional lag during rapid movements (``sometimes the spheres take some time to catch up"). These comments are consistent with the extrapolation optimization and its limits under high acceleration.

In response to the question on System Potential, participants identified a key theme of portability and accessibility. This system has the potential to democratize the hardware requirement for VR. Comments like ``I like that only an iPhone camera is needed because everybody has one" ``not everyone has [a Kinect/ Xbox] to travel with", and ``I can easily play games with my friends with this" reflect the awareness that such a system lowers the barrier to full body VR.

Further, participants also projected experiential potential of the system. Specifically, they stated use cases in three themes: dance and fitness gaming (``I can have Just Dance or fitness training in my pocket"), social VR avatar construction (``you can make full body avatars for VR games") and media production (``this can represent humans in games or animation").

\section{Discussion}
In this work, we developed a preliminary system for accessible embodied presence using full-body tracking with consumer devices such as the iPhone and Oculus Quest. Our quantitative results show that our system latency of $13.12\pm11.12$ sits comfortably below the 20 ms VR motion threshold, beyond which users typically experience perceptual discomfort and motion sickness \cite{raaen2015measuring}. The positional drift of $4.28\pm10.41 cm$ for anchor points warrants contextualization against the accuracy of dedicated VR tracking hardware. The HTC Vive Pro had been reported to exhibit systematic positional errors of the order of several centimeters \cite{bauer2021accuracy}, and the Oculus Rift S has an average 1.83cm room-scale environments \cite{monica2022evaluation}. Our 4.28cm error is higher than these positional systems, but that is to be expected, for we are deriving body joint positions through an uncalibrated mobile phone camera rather than purpose-built tracking hardware. Our approach trades some positional accuracy for full portability and the removal of a fixed camera constraint. Our qualitative results are promising. The participants' feedback map directly onto two of the three components of the sense of embodiment \cite{kilteni2012sense}, the sense of agency and the body completeness and visibility. The temporal synchrony of the phone tracking and the VR representation allows the experience in controlling the virtual body in real time (``[...] quite in sync with my movement"). The full body reconstruction allows for body completeness and visibility, which participants expressed through the sense of body ownership, that the virtual body is one's own and whole (``i can see myself doing jumping jacks"). The third component, self-location, was not explictly surfaced in participant comments, though the first-person perspective of the avatar is consistent with its activation.

\subsection{Design Implications}
Given our system development and pilot test, we discuss some design implications for developing future VR systems and extensions from our work.

\paragraph{Social VR} Our system's UDP broadcast design allows a single tracked user to be seen by multiple headsets on the same network simultaneously. This maps directly onto social VR scenarios such as group sessions and shared virtual spaces, where full body expressivity drives social connection \cite{maloney2020talking}. Platforms such as VRChat or Meta Horizon Worlds can integrate phone-based body tracking for users without dedicated motion capture equipment, allowing accessibility to full body movement tracking to a wider community. These shared virtual spaces can also support multi-agent social systems, providing embodied environments in which multiple human and artificial agents interact and produce emergent social dynamics \cite{ng2026social}.

\paragraph{Consumer game design} Physical game genres like dance, sport and fitness require full body input to realise their design intent. Our pipeline enables these experiences without peripheral hardware or chunky sets of cables or the physical limitation of moving within a small Field Of View (FOV) captured by the device array (an iPhone has a FOV of about 70-80 degrees for the main lens to 120 degrees for the ultra wide lens \cite{allain2022iphone13fov}). Further, the portability of our system allows for living room or apartment play without a dedicated space or setup.

\paragraph{Virtual rehabilitation} Precise body movement tracking at real-time rates in VR has clinical applications in physiotherapy and motor rehabilitation \cite{kim2020clinical}. Our portable pipeline extends this capability to home environments, enabling remote therapy that is now currently limited to clinic-based equipment. The pipeline's accuracy (4.28cm drift, 13.12ms latency) is within plausible ranges for low-complexity rehabilitation tasks, and has the potential to be used for designing clinical rehabilitation processes.

\subsection{Limitations and Future Work}
While our pipeline presents potential, there are two main limitations.
Firstly, the system currently tracks only one person. Multi-person tracking is a natural extension for future work. Multiple phones would broadcast to a shared VR space is a natural extension but requires body identity assignment and spatial harmonization across phone coordinate spaces.
Second, the extrapolation accuracy for detecting future movement degrades with non-linear movement because the algorithm assumes constant velocity. Future work involves extending the extrapolation model to incorporate acceleration or replace it with a learned motion prediction module.
Beyond motion, avatar visual fidelity also contributes to expressivity and identification. Real-time texture mapping on 3D assets \cite{lim2023reverse} and radiance field-based avatar texture transfer \cite{lim2024projecting} are complementary rendering techniques that our body joint pipeline could supply as input, pointing towards a full-stack accessible avatar system.

\section{Conclusion}
We present a fog computing pipeline for full body avatar tracking in VR that operates with only a smartphone and a VR headset. This pipeline captures body joints using an iPhone with an ARKit, broadcasts them over LAN and reconstructs a first-person avatar on an Oculus Quest at 90 FPS. A velocity-based extrapolation algorithm maintains smooth motion under frame rate mismatch and packet loss, reducing non-anchor error by eight times. A pilot user study shows the system produces genuine body ownership and embodied presence, with no reported dizziness.
Our system reduces the form factor for using VR for gaming and rehabilitation, making full body VR presence within reach for the average consumer without additional equipment, calibration or cloud infrastructure. We release this pipeline as a step towards accessible embodied presence in social VR and gaming.

\section*{Author Contributions}
A.X.W.L.: Conceptualization, methodology, Writing -- review \& editing. L.H.X.N.: Visualization, Writing -- original draft, Writing -- review \& editing. All authors approved the manuscript.

\section*{Funding}
This research received no external funding.

\section*{Informed Consent Statement}
Informed consent was obtained from all subjects involved in the study.

\section*{Data Availability Statement}
For knowledge sharing, we provide the code to the system and the anonymized results of our user study at \url{https://bit.ly/4wBNJFr}.

\section*{Conflicts of Interest}
The authors declare no conflicts of interest.

\section*{Abbreviations}
The following abbreviations are used in this manuscript:\\[4pt]
\noindent
\begin{tabular}{@{}ll}
AR & Augmented Reality \\
IMU & Inertial Measurement Unit \\
FPS & Frames Per Second\\
FOV & Field Of View \\
LAN & Local Area Network\\
TCP & Transmission Control Protocol \\
VR & Virtual Reality \\
UDP & User Datagram Protocol \\
\end{tabular}

\bibliographystyle{elsarticle-num}
\bibliography{references}

\end{document}